\documentclass[letterpaper]{article}
\usepackage[preprint]{aaai2027}
\usepackage[hyphens]{url}
\usepackage{graphicx}
\usepackage{natbib}
\usepackage{caption}
\usepackage{booktabs,multirow,makecell,array,tabularx}
\usepackage{amsmath,amssymb,mathtools,amsthm,bm}
\usepackage[protrusion=false]{microtype}
\usepackage{subcaption}
\usepackage{bbding}
\title{SAFE: Enhancing Time Series Anomaly Detection with Spectral-Anchor Guided Flow Matching}
\author{
    Yuxuan Li,
    Shengnan Tang,
    Chao Li\corresponding
}

\affiliations{
    College of Control Science and Engineering, Zhejiang University\\
    Hangzhou 310027, China\\
    yuxuan.li@zju.edu.cn, tsn@zju.edu.cn, chaoli@zju.edu.cn
}
\begin{document}

\maketitle

\begin{abstract}
While reconstruction-based methods dominate time series anomaly detection, their reliance on deterministic reconstruction often couples spectral-anchor regularities and irregular temporal fluctuations within the same reconstruction model, failing to sufficiently account for their distinct structural properties and dynamic behaviors. To address this, we propose \textbf{SAFE} (\textbf{S}pectral-\textbf{A}nchor guided \textbf{F}low matching \textbf{E}nhancement), a plug-and-play enhancement framework for time series anomaly detection. SAFE reuses the original detector to reconstruct spectral anchors and extract dominant spectral semantics as conditional guidance. Built upon this guidance, a lightweight spectral-dynamics generation branch models spectral dynamics over frequency-enhanced temporal representations, while spectral fluctuation masking adaptively defines observation and regeneration regions. This design yields complementary anomaly evidence: the spectral-anchor branch captures deviations from spectral-anchor regularities, while the generation pathway evaluates the distributional compatibility of spectral dynamics that may be weakly exposed by deterministic reconstruction alone. Extensive experiments on TSB-AD univariate and multivariate benchmarks show that SAFE consistently improves diverse reconstruction-based backbones and achieves competitive or state-of-the-art results, demonstrating its effectiveness as a plug-and-play enhancement framework for time series anomaly detection.
\end{abstract}

\begin{links}
    \link{Code}{https://github.com/lovelyy0409/SAFE}
\end{links}

\section{Introduction}
Time Series Anomaly Detection (TSAD) is crucial for monitoring industrial, aerospace, cloud, transportation, energy, and healthcare systems. Due to the scarcity and heterogeneity of anomaly labels, unsupervised reconstruction-based methods have become widely adopted, using reconstruction errors as anomaly indicators. This paradigm has been implemented with diverse architectures, including autoencoders, recurrent networks, adversarial and variational models, Transformers, convolutional backbones, and general time-series models \cite{sakurada2014anomaly,malhotra2015lstm,hundman2018detecting,zhou2019beatgan,su2019omnianomaly,xu2022anomaly,tuli2022tranad,wu2023timesnet,luo2024moderntcn,darban2024survey}.

Despite their success, reconstruction-based detectors still face limitations when modeling frequency-structured time series. Real-world sequences often contain dominant spectral-temporal regularities, such as periodic or slowly varying components, together with spectral dynamics induced by amplitude and frequency variations. Prior studies have highlighted the importance of periodicity, temporal variation, and frequency-domain modeling for time-series representation learning \citep{kim2022revin,liu2022nonstationary,wu2023timesnet,zhou2022fedformer,xu2024fits}, while recent TSAD works further show that exposing spectral variations through frequency representations, temporal-frequency masking, and frequency patching helps reveal fine-grained anomaly-related patterns \citep{fang2024tfmae,wu2025catch}. However, most reconstruction-based detectors still model dominant spectral structures and spectral dynamics with a single deterministic reconstruction objective, where both are encoded by the same backbone, reconstructed through the same model, and evaluated by the same residual-based score. This unified treatment weakens the discriminability of residual-based anomaly evidence, since deviations from dominant spectral-anchor structures and mismatches in spectral dynamics are not explicitly separated, limiting the ability of reconstruction errors to characterize complex abnormal behaviors \citep{li2021smoothness,cognos2026,gong2019memae,bouman2025unreliable,xiao2021memaae}.

This limitation stems from the fact that dominant spectral structures and spectral dynamics require different modeling mechanisms. The former can serve as spectral-anchor references for reconstruction, whereas the latter involve time-varying frequency behaviors that are difficult to fully characterize with deterministic reconstruction alone. Moreover, raw reconstruction residuals may be temporally correlated, non-Gaussian, and unreliable for anomaly scoring \cite{li2021smoothness,cognos2026}, while probabilistic and generative models are effective in modeling uncertainty and complex temporal distributions \citep{rasul2021timegrad,tashiro2021csdi,kollovieh2025tsflow,lipman2023flow,liu2023rectified}. Motivated by these observations, we distinguish two spectral views: \textbf{spectral anchors}, which denote dominant spectral-temporal regularities used for reconstruction and conditional guidance, and \textbf{spectral dynamics}, which denote time-varying frequency behaviors
better characterized through conditional distribution modeling. This motivates a lightweight framework that preserves reconstruction-based compatibility while introducing spectral-anchor-guided generative modeling for spectral dynamics.

To this end, we propose SAFE, a lightweight plug-and-play TSAD enhancement framework with two coordinated branches: a Spectral-Anchor Reconstruction Branch and a Spectral-Dynamics Generation Branch. The former retains the original encoder--decoder detector to reconstruct compact dominant spectral structures, while the latter models frequency-enhanced spectral dynamics through spectral-anchor-guided conditional flow matching. By conditioning generation on flow time and latent spectral-anchor semantics, SAFE introduces generative distributional modeling for spectral dynamics and produces anomaly evidence from both reconstruction and generation discrepancies. Without introducing heavier backbones, SAFE provides a structural plug-in enhancement with minimal architectural overhead. Our contributions are summarized as follows:

\begin{itemize}

\item We propose SAFE, a lightweight plug-and-play dual-branch enhancement framework for TSAD. It equips existing encoder--decoder detectors with spectral-anchor guided flow matching generation, without modifying their backbone architectures.

\item We introduce a spectral-anchor guided generation mechanism that models spectral dynamics under spectral anchor guidance, providing a new distribution-aware perspective for anomaly scoring.

\item Extensive experiments demonstrate the effectiveness and competitiveness of SAFE. SAFE consistently improves diverse TSAD methods across datasets, and comprehensive evaluations on all univariate and multivariate datasets show that SAFE-enhanced detectors achieve leading performance over current SOTA baselines.

\end{itemize}

\section{Related Work}
\subsection{Time Series Anomaly Detection}
Time series anomaly detection is commonly formulated in unsupervised settings due to scarce anomaly labels in real-world systems. Early density-, distance-, clustering-, and isolation-based methods detect deviations from normal distributions \citep{breunig2000lof,liu2008iforest}, but often fail to capture long-range dependencies and multivariate interactions. Deep TSAD methods mainly rely on prediction or reconstruction errors \citep{malhotra2015lstm,hundman2018detecting,su2019omnianomaly,zhou2019beatgan}, while recent studies improve temporal representation learning with Transformers, general-purpose backbones, and frequency-aware designs \citep{xu2022anomaly,tuli2022tranad,wu2023timesnet,luo2024moderntcn,fang2024tfmae,wu2025catch}. However, most detectors still rely on a single deterministic backbone to process heterogeneous temporal patterns, making compact spectral regularities and dynamic spectral variations difficult to handle within the same reconstruction model. SAFE addresses this limitation with a dual-view plug-and-play framework: the reconstruction view captures spectral-anchor regularities, while the generative view models spectral dynamics, reducing the burden of forcing structurally different information into one deterministic reconstructor.
\subsection{Generative Time Series Modeling}
Generative models have become increasingly important for time series analysis because of their ability to model uncertainty, stochastic dynamics, and complex temporal distributions. Diffusion and score-based models have been applied to probabilistic forecasting and imputation, such as TimeGrad and CSDI \citep{rasul2021timegrad,tashiro2021csdi}. In TSAD, diffusion-based methods including ImDiffusion, DiffAD, D3R, and ICDiffAD use generative reconstruction, imputation, or denoising to recover normal patterns and reveal anomalous behaviors through generative discrepancies \citep{chen2023imdiffusion,xiao2023diffad,wang2023d3r,zhang2026icdiffad}. While effective, these methods are often designed as standalone detectors and may introduce non-trivial sampling or model complexity. Flow matching and stochastic interpolants offer a more direct formulation for learning continuous transports from simple source distributions to data distributions \citep{lipman2023flow,albergo2023stochastic,liu2023rectified}. Different from standalone generative detectors, SAFE adopts flow matching as a plug-in generative modeling component: spectral anchors provide semantic guidance, while the spectral-dynamics generation branch learns anchor-conditioned transport over frequency-enhanced temporal representations, preserving compatibility with existing TSAD backbones.

\begin{figure*}[t]
  \centering     
  \includegraphics[width=\linewidth]{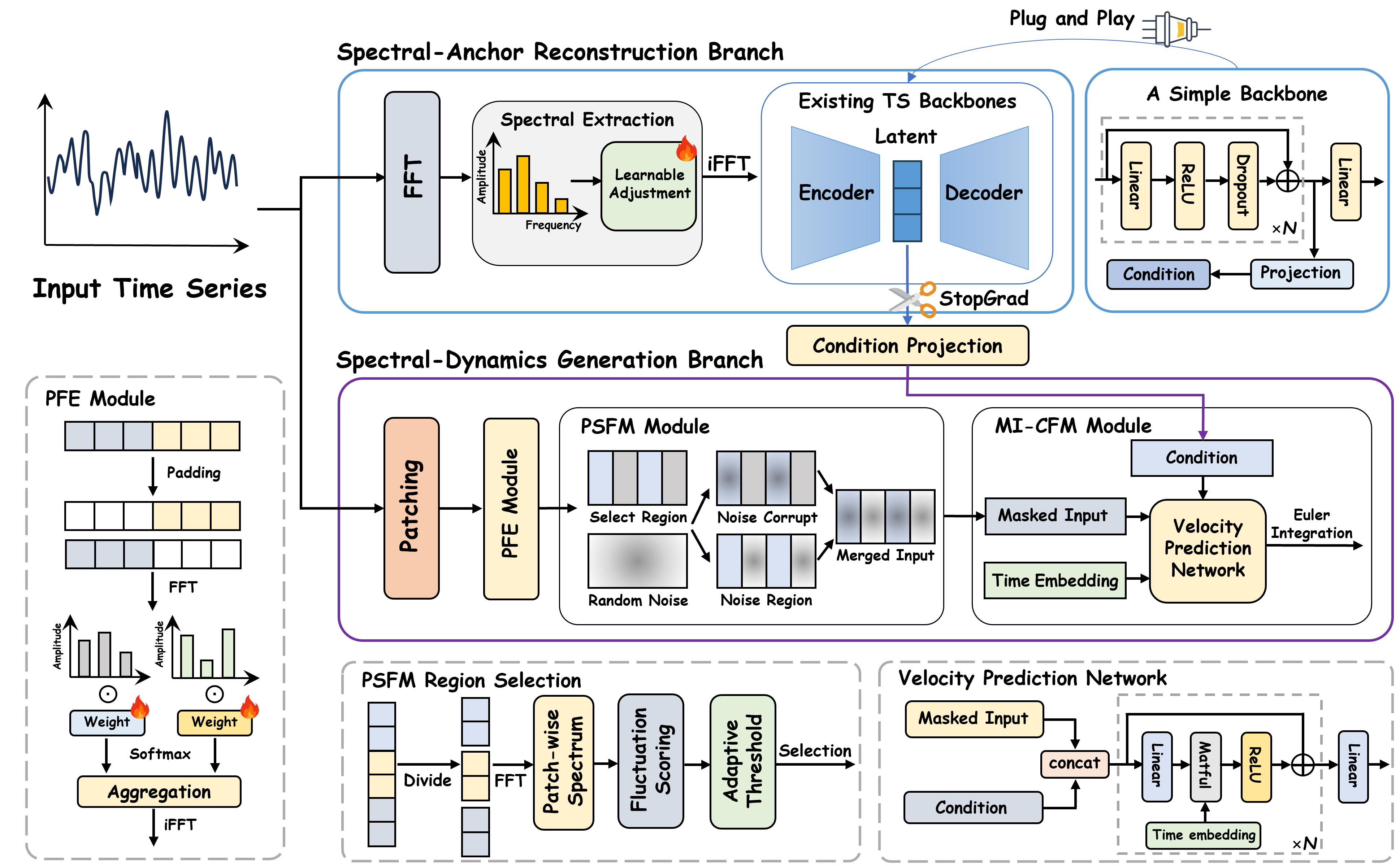}    
  \caption{Overview of our proposed framework. The Spectral-Anchor Reconstruction Branch models dominant spectral structures, and the Spectral-Dynamics Generation Branch models spectral dynamics through Spectral-Anchor Guided Conditional Flow~Matching.}
  \label{Framework} %
\end{figure*}

\section{Preliminaries}
\subsection{Flow Matching and Conditional Generation}

Flow Matching provides a continuous-time generative framework that learns a velocity field from a simple source distribution $p_0$ to a target data distribution $p_1$ \citep{lipman2023flow,albergo2023stochastic,liu2023rectified}. Given a source sample $\mathbf{z}_0\sim p_0$, usually Gaussian noise, and a target sample $\mathbf{z}_1\sim p_1$, a probability path can be constructed by linear interpolation:
\begin{equation}
    \mathbf{z}_t=(1-t)\mathbf{z}_0+t\mathbf{z}_1,
    \quad t\sim\mathcal{U}(0,1).
\end{equation}
The corresponding analytical velocity field is:
\begin{equation}
    \mathbf{v}^{\star}(\mathbf{z}_t,t)
    =
    \frac{d\mathbf{z}_t}{dt}
    =
    \mathbf{z}_1-\mathbf{z}_0.
\end{equation}
A neural velocity model is trained to approximate this field:
\begin{equation}
    \mathcal{L}_{\mathrm{FM}}
    =
    \mathbb{E}_{t,\mathbf{z}_0,\mathbf{z}_1}
    \left[
    \left\|
    \mathbf{v}_{\theta}(\mathbf{z}_t,t)
    -
    (\mathbf{z}_1-\mathbf{z}_0)
    \right\|_2^2
    \right].
\end{equation}

In conditional generation, the target distribution depends on contextual information $\mathbf{c}$, such as temporal patterns or latent states. Conditional Flow Matching therefore extends the velocity model as $\mathbf{v}_{\theta}(\mathbf{z}_t,t,\mathbf{c})$, and optimizes:
\begin{equation}
    \mathcal{L}_{\mathrm{CFM}}
    =
    \mathbb{E}_{t,\mathbf{z}_0,\mathbf{z}_1,\mathbf{c}}
    \left[
    \left\|
    \mathbf{v}_{\theta}(\mathbf{z}_t,t,\mathbf{c})
    -
    (\mathbf{z}_1-\mathbf{z}_0)
    \right\|_2^2
    \right].
\end{equation}
Equivalently, the model learns a conditional generative distribution $p_{\theta}(\mathbf{z}_1\mid \mathbf{c})$, where $\mathbf{c}$ guides the velocity field from noise to data. This formulation is suitable for anomaly detection because it allows the model to evaluate whether complex spectral dynamics are compatible with the normal distribution under a given temporal context.
\subsection{Problem Formulation}
Let $\mathbf{X}\in\mathbb{R}^{T\times C}$ denote a multivariate time-series segment with length $T$ and $C$ variables. Time series anomaly detection aims to assign an anomaly score sequence $\mathbf{S}=\{s_t\}_{t=1}^{T}\in\mathbb{R}^{T}$, where a larger score indicates lower compatibility with normal temporal dynamics. The predicted anomaly label is obtained by thresholding:
\begin{equation}
    \hat{y}_t = \mathbb{I}(s_t > \gamma), 
    \quad \hat{y}_t\in\{0,1\}.
\end{equation}
In the unsupervised setting, only normal samples are available during training, and the detector is expected to produce high scores for abnormal temporal behaviors during inference.

\section{Methodology}
\subsection{Framework Overview}
We propose \textbf{SAFE}, a lightweight plug-and-play
enhancement framework for reconstruction-based time
series anomaly detection. SAFE introduces two
collaborative branches: the
\textbf{Spectral-Anchor Reconstruction Branch}
and the \textbf{Spectral-Dynamics Generation Branch},
reusing backbone reconstruction and representation
interfaces within a common training and scoring
framework.

\subsection{Spectral-Anchor Reconstruction Branch}

The \textbf{Spectral-Anchor Reconstruction Branch} aims to extract compact dominant spectral structures as  spectral-anchor references. Since time series may exhibit mild amplitude variations and phase shifts, we use a \textbf{learnable spectral correction} that preserves the Top-$k$ spectral prior to extract spectral-anchor information allowing bounded amplitude and phase refinements.

Let $\mathcal{F}_{r}(\cdot)$ and $\mathcal{F}_{r}^{-1}(\cdot)$ denote the real-valued Fourier transform and its inverse along the temporal dimension. Given an input series $\mathbf{X}$, we compute its spectrum as $\mathbf{U}=\mathcal{F}_{r}(\mathbf{X})$. To construct compact spectral anchors, we apply a Top-$k$ spectral selection operator $\operatorname{TopK}(\cdot)$ that preserves the $K$ frequency components with the largest amplitudes. To make the selected dominant spectrum mildly adaptive, we allow optional bounded amplitude and phase corrections:

\begin{equation}
\begin{aligned}
\mathbf{U}_{\mathrm{anc}}
={}&\operatorname{TopK}(\mathbf{U})
\odot[1+\alpha_a\tanh(\boldsymbol{\Delta}_a)]\\
&\odot\exp\!\left(
j\alpha_\phi\tanh(\boldsymbol{\Delta}_\phi)
\right).
\end{aligned}
\end{equation}
\begin{equation}
    \mathbf{X}_{\mathrm{anc}}
    =
    \mathcal{F}_{r}^{-1}
    \left(
    \mathbf{U}_{\mathrm{anc}}
    \right),
\end{equation}
where $\boldsymbol{\Delta}_a$ and
$\boldsymbol{\Delta}_\phi$ are learnable amplitude
and phase correction parameters, while $\alpha_a$
and $\alpha_\phi$ control their respective strengths. Setting both strengths to zero recovers the original Top-$k$ spectrum.
\begin{equation}
    \mathbf{H}_{\mathrm{anc}}
    =
    E_{\phi}
    \left(
    \mathbf{X}_{\mathrm{anc}}
    \right),
    \quad
    \widehat{\mathbf{X}}_{\mathrm{anc}}
    =
    D_{\phi}
    \left(
    \mathbf{H}_{\mathrm{anc}}
    \right),
\end{equation}
where $\mathbf{H}_{\mathrm{anc}}$ denotes the spectral-anchor latent representation. The encoder $E_{\phi}$ and decoder $D_{\phi}$ are reused from the backbone. The reconstruction objective is:
\begin{equation}
    \mathcal{L}_{\mathrm{anc}}
    =
    \lVert 
    \mathbf{X}_{\mathrm{anc}}
    -
    \widehat{\mathbf{X}}_{\mathrm{anc}}
    \rVert _2^2.
\end{equation}
During inference, the spectral-anchor anomaly score is computed as:
\begin{equation}
    \mathbf{S}_{\mathrm{anc}}
    =
    \lVert 
    \widehat{\mathbf{X}}_{\mathrm{anc}}
    -
    \mathbf{X}_{\mathrm{anc}}
    \rVert _{2}^{2}.
\end{equation}
This branch provides both spectral-anchor reconstruction evidence and latent semantic guidance for the spectral-dynamics generation branch.

\subsection{Patch-wise Frequency Enhancement}

The \textbf{Spectral-Dynamics Generation Branch} constructs a frequency-enhanced view of the original sequence. This view exposes local spectral dynamics.

Specifically, we divide $\mathbf{X}$ into overlapping patches of length $P$ and stride $s$, with
$\mathbf{P}_i\in\mathbb{R}^{P\times C}$. Each patch is placed back into its original temporal coordinate and zero-padded to the full window length:
$\widetilde{\mathbf{P}}_i=\operatorname{Pad}(\mathbf{P}_i)\in\mathbb{R}^{T\times C}$. The padded patch is transformed into the frequency domain as
$\mathbf{U}_i=\mathcal{F}(\widetilde{\mathbf{P}}_i)$. This zero-padding aligns the patch spectra on a shared frequency grid, enabling frequency patterns from different temporal regions to be compared and fused.

A lightweight spectral gating network $G_{\psi}$ estimates frequency-wise importance weights $\mathbf{A}_i=Softmax(G_{\psi}(\mathbf{U}_i))$. The enhanced spectrum and sequence are obtained by:
\begin{equation}
    \mathbf{U}_{\mathrm{enh}}
    =
    \sum_{i=1}^{N}
    \mathbf{A}_i
    \odot
    \mathbf{U}_i,
    \quad
    \mathbf{X}_{\mathrm{enh}}
    =
    \mathcal{F}^{-1}(\mathbf{U}_{\mathrm{enh}}).
\end{equation}
The resulting $\mathbf{X}_{\mathrm{enh}}$ is not a hand-crafted residual, but a frequency-enhanced representation of the original sequence. It amplifies spectral dynamics that may carry abnormal evidence and serves as the target representation for conditional flow~matching.

\subsection{Spectral-Anchor Guided Conditional Flow Matching}

Given the frequency-enhanced representation $\mathbf{X}_{\mathrm{enh}}$, SAFE learns the normal transport field of spectral dynamics under spectral-anchor guidance. Let $\mathbf{z}_1=\mathbf{X}_{\mathrm{enh}}$ and $\mathbf{z}_0\sim\mathcal{N}(\mathbf{0},\mathbf{I})$. Following Flow Matching \citep{lipman2023flow,albergo2023stochastic,liu2023rectified}, we construct the linear transport path:
\begin{equation}
    \mathbf{z}_t
    =
    (1-t)\mathbf{z}_0
    +
    t\mathbf{z}_1,
    \quad
    t\sim\mathcal{U}(0,1),
\end{equation}
with target velocity $\mathbf{v}^{\star}=\mathbf{z}_1-\mathbf{z}_0$.

To inject spectral-anchor semantics, the latent representation from the Spectral-Anchor Reconstruction Branch is projected and aligned as:
\begin{gather}
\mathbf{C}_{\mathrm{anc}} = \operatorname{sg}(\Pi(\mathbf{H}_{\mathrm{anc}})),\\
\intertext{where $\operatorname{sg}(\cdot)$ denotes the stop-gradient operation. The conditional velocity field is parameterized as $\mathbf{v}_{\theta}(\mathbf{z}_t,t,\mathbf{C}_{\mathrm{anc}})$ and optimized by:}
\mathcal{L}_{\mathrm{flow}} = 
    \mathbb{E}_{t,\mathbf{z}_0,\mathbf{z}_1}
    \left[
    \lVert 
    \mathbf{v}_{\theta}
    (
    \mathbf{z}_t,t,\mathbf{C}_{\mathrm{anc}}
    )
    -
    (
    \mathbf{z}_1-\mathbf{z}_0
    )
    \rVert _2^2
    \right].
\end{gather}

We instantiate the conditional velocity field with a \textbf{Lightweight Conditional Residual MLP}, instead of introducing another heavy backbone. Given $\mathbf{z}_t$ and $\mathbf{C}_{\mathrm{anc}}$, the input feature is formed as:
\begin{equation}
    \mathbf{Q}_0
    =
    \operatorname{Concat}
    [
    \mathbf{z}_t,
    \mathbf{C}_{\mathrm{anc}}
    ].
\end{equation}
The flow time $t$ is encoded as a learnable embedding and used to modulate hidden features through FiLM-style conditional linear layers \citep{perez2018film}:
\begin{equation}
    \operatorname{CondLinear}(\mathbf{Q},t)
    =
    \boldsymbol{\gamma}_t
    \odot
    (
    \mathbf{Q}\mathbf{W}
    +
    \mathbf{b}
    ),
\end{equation}
where $\boldsymbol{\gamma}_t$ is the projected time embedding. The velocity network stacks several conditional residual MLP blocks:
\begin{equation}
    \mathbf{Q}^{\ell+1}
    =
    \sigma
    \left(
    \operatorname{CondLinear}_{\ell}
    (
    \mathbf{Q}^{\ell},t
    )
    \right)
    +
    \mathbf{Q}^{\ell},
    \,
    \mathbf{v}_{\theta}
    =
    \operatorname{Proj}_{o}
    (
    \mathbf{Q}^{L}
    ).
\end{equation}
The overall training objective is:
\begin{equation}
    \mathcal{L}
    =
    \mathcal{L}_{\mathrm{anc}}
    +
    \alpha
    \mathcal{L}_{\mathrm{flow}}.
\end{equation}

This formulation turns the generative branch into an anchor-conditioned normal transport model, where spectral-anchor semantics guide the distributional modeling of frequency-enhanced spectral dynamics without introducing an additional heavy sequence backbone.

\subsection{Patch-wise Spectral-Fluctuation Masking}

During inference, SAFE adaptively constructs
observation and regeneration regions.
We introduce \textbf{Patch-wise Spectral-Fluctuation
Masking (PSFM)} to guide this partition using
local spectral flatness.

For each patch $\mathbf{P}_i$, we compute its amplitude spectrum
$\mathbf{A}^{\mathrm{amp}}_i=|\mathcal{F}(\mathbf{P}_i)|$. The PSFM score is its spectral flatness:
\begin{equation}
    r_i
    =
    \operatorname{PSFM}
    (
    \mathbf{A}^{\mathrm{amp}}_i
    )
    =
    \frac{
    \exp
    \left(
    \frac{1}{K}
    \sum_{k=1}^{K}
    \ln
    (
    \mathbf{A}^{\mathrm{amp}}_{i,k}
    +
    \epsilon
    )
    \right)
    }{
    \frac{1}{K}
    \sum_{k=1}^{K}
    \mathbf{A}^{\mathrm{amp}}_{i,k}
    +
    \epsilon
    }.
\end{equation}

A larger PSFM score indicates a more even spectral distribution.
For each input window and channel, we set
$\mathbf{O}=\mathbb{I}[
\mathbf{R}_{\mathrm{psfm}}>
\tau\overline{\mathbf{R}}_{\mathrm{psfm}}]$
and $\mathbf{M}_{\mathrm{psfm}}=1-\mathbf{O}$,
where $\mathbf{R}_{\mathrm{psfm}}$ denotes temporally
mapped patch scores, the bar denotes their temporal
mean, and $\tau$ is a threshold coefficient.
Here, $\mathbf{M}_{\mathrm{psfm}}=1$ indicates regions
for regeneration and $\mathbf{O}=1$ denotes observed
context. PSFM is used only during inference and
introduces no additional training loss.

\newcommand{\oursresult}[2]{%
  \textbf{#1}\,(#2)%
}

\begin{table*}[!t]
\centering
{\scriptsize
\setlength{\tabcolsep}{0.26mm}
\begin{tabular}{@{}c||cc||cc||cc||cc||cc||cc||cc}
\toprule

\textbf{Datasets}
& \multicolumn{2}{c||}{\textbf{SMD}}
& \multicolumn{2}{c||}{\textbf{MSL}}
& \multicolumn{2}{c||}{\textbf{PSM}}
& \multicolumn{2}{c||}{\textbf{SMAP}}
& \multicolumn{2}{c||}{\textbf{TAO}}
& \multicolumn{2}{c||}{\textbf{SWaT}}
& \multicolumn{2}{c}{\textbf{Exathlon}} \\
\hline

\textbf{Models}
& Vanilla & \textbf{Ours} ($\uparrow$\%)
& Vanilla & \textbf{Ours} ($\uparrow$\%)
& Vanilla & \textbf{Ours} ($\uparrow$\%)
& Vanilla & \textbf{Ours} ($\uparrow$\%)
& Vanilla & \textbf{Ours} ($\uparrow$\%)
& Vanilla & \textbf{Ours} ($\uparrow$\%)
& Vanilla & \textbf{Ours} ($\uparrow$\%) \\
\hline

OmniAnomaly
& \underline{.1744}
& \oursresult{.3078}{76.5}
& \underline{.2163}
& \oursresult{.3498}{61.7}
& \underline{.1601}
& \oursresult{.1861}{16.2}
& \underline{.1239}
& \oursresult{.1784}{44.0}
& \underline{.8133}
& \oursresult{.8403}{3.3}
& \underline{.1502}
& \oursresult{.4822}{221.0}
& \underline{.8386}
& \oursresult{.9515}{13.5} \\
\hline

AnomalyTransformer
& \underline{.0674}
& \oursresult{.3731}{453.6}
& \underline{.1156}
& \oursresult{.3356}{190.3}
& \underline{.2094}
& \oursresult{.4040}{92.9}
& \underline{.0625}
& \oursresult{.2021}{223.4}
& \underline{.7704}
& \oursresult{.8047}{4.5}
& \underline{.1806}
& \oursresult{.4952}{174.2}
& \underline{.1021}
& \oursresult{.9852}{864.9} \\
\hline

Donut
& \underline{.1944}
& \oursresult{.3752}{93.0}
& \underline{.3001}
& \oursresult{.3374}{12.4}
& \underline{.1951}
& \oursresult{.3162}{62.1}
& \underline{.1825}
& \oursresult{.2088}{14.4}
& \underline{.7496}
& \oursresult{.7957}{6.1}
& \underline{.4358}
& \oursresult{.5133}{17.8}
& \underline{.6604}
& \oursresult{.9747}{47.6} \\
\hline

TimesNet
& \underline{.1418}
& \oursresult{.3900}{175.0}
& \underline{.1720}
& \oursresult{.2621}{52.4}
& \underline{.1401}
& \oursresult{.3260}{132.7}
& \underline{.0940}
& \oursresult{.2029}{115.9}
& \underline{.7857}
& \oursresult{.8069}{2.7}
& \underline{.1357}
& \oursresult{.5178}{281.6}
& \underline{.4213}
& \oursresult{.9923}{135.5} \\
\hline

FITS
& \underline{.1727}
& \oursresult{.3384}{95.9}
& \underline{.1719}
& \oursresult{.3177}{84.8}
& \underline{.1319}
& \oursresult{.4026}{205.2}
& \underline{.0785}
& \oursresult{.2674}{240.6}
& \underline{.7805}
& \oursresult{.7995}{2.4}
& \underline{.1468}
& \oursresult{.4547}{209.7}
& \underline{.6310}
& \oursresult{.9611}{52.3} \\
\hline

TimeMixer
& \underline{.2842}
& \oursresult{.3799}{33.7}
& \underline{.1305}
& \oursresult{.2108}{61.5}
& \underline{.1878}
& \oursresult{.4322}{130.1}
& \underline{.1354}
& \oursresult{.1964}{45.1}
& \underline{.7856}
& \oursresult{.8053}{2.5}
& \underline{.1523}
& \oursresult{.5244}{244.3}
& \underline{.7956}
& \oursresult{.9850}{23.8} \\
\midrule

\textbf{AVG}
& \underline{.1725}
& \oursresult{.3607}{109.1}
& \underline{.1844}
& \oursresult{.3022}{63.9}
& \underline{.1707}
& \oursresult{.3445}{101.8}
& \underline{.1128}
& \oursresult{.2093}{85.5}
& \underline{.7809}
& \oursresult{.8087}{3.6}
& \underline{.2002}
& \oursresult{.4979}{148.7}
& \underline{.5748}
& \oursresult{.9750}{69.6} \\

\bottomrule
\end{tabular}
}
\caption{Comparison of anomaly detection performance between the Vanilla method and SAFE (Ours) across seven multivariate datasets in TSB-AD-M.
The table reports the \textbf{VUS-PR} metric.
Vanilla results are \underline{underlined}, while SAFE results are highlighted in \textbf{bold}, with relative improvements reported in parentheses.}
\label{tab:main}
\end{table*}

\begin{table*}[!t]
\centering
{\scriptsize
\setlength{\tabcolsep}{0.26mm}
\begin{tabular}{@{}c||cc||cc||cc||cc||cc||cc||cc}
\toprule

\textbf{Datasets}
& \multicolumn{2}{c||}{\textbf{CATSv2}}
& \multicolumn{2}{c||}{\textbf{OPPORTUNITY}}
& \multicolumn{2}{c||}{\textbf{LTDB}}
& \multicolumn{2}{c||}{\textbf{MITDB}}
& \multicolumn{2}{c||}{\textbf{MSL}}
& \multicolumn{2}{c||}{\textbf{NAB}}
& \multicolumn{2}{c}{\textbf{SMAP}} \\
\hline

\textbf{Models}
& Vanilla & \textbf{Ours} ($\uparrow$\%)
& Vanilla & \textbf{Ours} ($\uparrow$\%)
& Vanilla & \textbf{Ours} ($\uparrow$\%)
& Vanilla & \textbf{Ours} ($\uparrow$\%)
& Vanilla & \textbf{Ours} ($\uparrow$\%)
& Vanilla & \textbf{Ours} ($\uparrow$\%)
& Vanilla & \textbf{Ours} ($\uparrow$\%) \\
\hline

OmniAnomaly
& \underline{.1207}
& \oursresult{.1711}{41.8}
& \underline{.6083}
& \oursresult{.8223}{35.2}
& \underline{.3224}
& \oursresult{.3799}{17.8}
& \underline{.0968}
& \oursresult{.1506}{55.6}
& \underline{.2491}
& \oursresult{.4051}{62.6}
& \underline{.1903}
& \oursresult{.3029}{59.2}
& \underline{.1471}
& \oursresult{.4101}{178.8} \\
\hline

AnomalyTransformer
& \underline{.0526}
& \oursresult{.3640}{592.0}
& \underline{.0706}
& \oursresult{.8045}{1039.5}
& \underline{.2654}
& \oursresult{.4513}{70.0}
& \underline{.0853}
& \oursresult{.2091}{145.1}
& \underline{.1414}
& \oursresult{.3921}{177.3}
& \underline{.1362}
& \oursresult{.2940}{115.9}
& \underline{.0943}
& \oursresult{.4947}{424.6} \\
\hline

Donut
& \underline{.0829}
& \oursresult{.2809}{238.8}
& \underline{.1793}
& \oursresult{.6474}{261.1}
& \underline{.3122}
& \oursresult{.4557}{46.0}
& \underline{.0953}
& \oursresult{.1834}{92.4}
& \underline{.2036}
& \oursresult{.4539}{122.9}
& \underline{.1827}
& \oursresult{.3270}{79.0}
& \underline{.3137}
& \oursresult{.4803}{53.1} \\
\hline

TimesNet
& \underline{.1044}
& \oursresult{.3589}{243.8}
& \underline{.0531}
& \oursresult{.6952}{1209.2}
& \underline{.2942}
& \oursresult{.3893}{32.3}
& \underline{.0836}
& \oursresult{.1764}{111.0}
& \underline{.3093}
& \oursresult{.3385}{9.4}
& \underline{.2032}
& \oursresult{.2945}{44.9}
& \underline{.3846}
& \oursresult{.4516}{17.4} \\
\hline

FITS
& \underline{.1713}
& \oursresult{.3486}{103.5}
& \underline{.0706}
& \oursresult{.1882}{166.6}
& \underline{.3364}
& \oursresult{.3953}{17.5}
& \underline{.0901}
& \oursresult{.1713}{90.1}
& \underline{.3576}
& \oursresult{.4567}{27.7}
& \underline{.2443}
& \oursresult{.3295}{34.9}
& \underline{.4249}
& \oursresult{.5743}{35.2} \\
\hline

TimeMixer
& \underline{.2496}
& \oursresult{.3263}{30.7}
& \underline{.0776}
& \oursresult{.7124}{818.0}
& \underline{.3476}
& \oursresult{.4464}{28.4}
& \underline{.1431}
& \oursresult{.1638}{14.5}
& \underline{.2929}
& \oursresult{.3999}{36.5}
& \underline{.2306}
& \oursresult{.2734}{18.6}
& \underline{.4416}
& \oursresult{.4500}{1.9} \\
\midrule

\textbf{AVG}
& \underline{.1303}
& \oursresult{.3083}{136.7}
& \underline{.1766}
& \oursresult{.6450}{265.3}
& \underline{.3130}
& \oursresult{.4197}{34.1}
& \underline{.0990}
& \oursresult{.1758}{77.5}
& \underline{.2590}
& \oursresult{.4077}{57.4}
& \underline{.1979}
& \oursresult{.3036}{53.4}
& \underline{.3010}
& \oursresult{.4768}{58.4} \\

\bottomrule
\end{tabular}
}
\caption{Comparison of anomaly detection performance between the Vanilla method and SAFE (Ours) across univariate datasets in TSB-AD-U.
The table reports the \textbf{VUS-PR} metric.
Vanilla results are \underline{underlined}, while SAFE results are highlighted in \textbf{bold}, with relative improvements reported in parentheses.}
\label{tab:main_univariate}
\end{table*}

\subsection{Masked Imputation Conditional Flow Matching}

Given the PSFM mask, SAFE performs conditional generation
through iterative endpoint estimation with re-noising
and observation injection. We initialize
$\widehat{\mathbf{Z}}_1^{(0)}
\sim\mathcal{N}(\mathbf{0},\mathbf{I})$
and use $K$ refinement rounds.
At round $k=0,\ldots,K-1$, let $t_k=k/K$ and draw
$\boldsymbol{\epsilon}_k\sim
\mathcal{N}(\mathbf{0},\mathbf{I})$:
\begin{gather}
\mathbf{Z}_{t_k}^{(k)}
=t_k\widehat{\mathbf{Z}}_1^{(k)}
+(1-t_k)\boldsymbol{\epsilon}_k.\\
\intertext{The observed context is injected at the same noise level:}
\widetilde{\mathbf{Z}}_{t_k}^{(k)}
=\mathbf{M}_{\mathrm{psfm}}\odot\mathbf{Z}_{t_k}^{(k)}
+\mathbf{O}\odot
\left[t_k\mathbf{X}_{\mathrm{enh}}+(1-t_k)\boldsymbol{\epsilon}_k\right].
\end{gather}
The same noise tensor is used in both regions within
each round. We predict
$\mathbf{v}_k=\mathbf{v}_\theta(
\widetilde{\mathbf{Z}}_{t_k}^{(k)},
t_k,\mathbf{C}_{\mathrm{anc}})$
and update the endpoint estimate as
$\widehat{\mathbf{Z}}_1^{(k+1)}
=\widetilde{\mathbf{Z}}_{t_k}^{(k)}
+(1-t_k)\mathbf{v}_k$.
The final estimate
$\widehat{\mathbf{Z}}_1^{(K)}$
is used as $\widehat{\mathbf{X}}_{\mathrm{enh}}$.

The flow generation anomaly score is computed as:
\begin{equation}
    \mathbf{S}_{\mathrm{enh}}
    =
    \lVert 
    \widehat{\mathbf{X}}_{\mathrm{enh}}
    -
    \mathbf{X}_{\mathrm{enh}}
    \rVert _{2}^{2}.
\end{equation}
If the selected spectral dynamics are normal-compatible under the spectral-anchor context, they can be faithfully regenerated; otherwise the generated pattern deviates from the observation and yields a high anomaly score.
\subsection{Score Integration}

SAFE finally combines the spectral anchor reconstruction evidence and spectral dynamics generation evidence:
\begin{equation}
    \mathbf{S}
    =
    \mathbf{S}_{\mathrm{anc}}
    +
    \lambda
    \mathbf{S}_{\mathrm{enh}},
\end{equation}

Here, $\lambda$ balances the spectral-anchor
reconstruction score and the spectral-dynamics
generation score. We set $\lambda=1$ without
separate score normalization.
The final score integrates deviations from spectral
anchors with the reconstruction discrepancy of
spectral dynamics under anchor-guided~generation.

\section{Experiments}
\subsection{Experimental Settings}

\paragraph{TSB-AD Benchmark.}
We evaluate SAFE on the TSB-AD benchmark \citep{liu2024elephant}, which contains both univariate and multivariate time series, denoted as TSB-AD-U and TSB-AD-M, respectively. Each category is further divided into a \emph{Tuning} split for hyperparameter selection and an \emph{Eval} split for final evaluation. TSB-AD-U contains 48 tuning and 350 evaluation series, while TSB-AD-M contains 20 tuning and 180 evaluation series. The average lengths of the evaluation series are 51,866.7 and 108,826.7 time steps, respectively. The reported anomaly ratios on the evaluation splits are 4.5\% for TSB-AD-U and 5.0\% for TSB-AD-M.

\subsection{Evaluation Metrics}

Following the official TSB-AD protocol \citep{liu2024elephant}, we report VUS-PR, VUS-ROC, AUC-PR, AUC-ROC, and Point-F1. We use VUS-PR as the primary metric in plug-and-play evaluation, as it provides a threshold-independent assessment of anomaly detection performance over varying temporal regions, making it suitable for TSAD evaluation.
\begin{table*}[!t]
\centering
{\small
\setlength{\tabcolsep}{0.77mm}
\begin{tabular}{cccc||cc||cc||cc||cc||cc}
\toprule
\multicolumn{4}{c||}{\textbf{Datasets}}
& \multicolumn{2}{c||}{\textbf{SMD}}
& \multicolumn{2}{c||}{\textbf{MSL}}
& \multicolumn{2}{c||}{\textbf{SVDB}}
& \multicolumn{2}{c||}{\textbf{SMAP}}
& \multicolumn{2}{c}{\textbf{GECCO}} \\
\hline

\multicolumn{1}{c}{FFT}
& \multicolumn{1}{c}{Cond}
& \multicolumn{1}{c}{Freq}
& \multicolumn{1}{c||}{Mask}
& VUS-PR & VUS-ROC
& VUS-PR & VUS-ROC
& VUS-PR & VUS-ROC
& VUS-PR & VUS-ROC
& VUS-PR & VUS-ROC \\
\hline

\XSolidBrush & \XSolidBrush & \XSolidBrush & \XSolidBrush
& 0.0674 & 0.5009
& 0.1156 & 0.5060
& 0.0648 & 0.5001
& 0.0625 & 0.5083
& 0.0226 & 0.4972 \\
\cline{5-14}

\Checkmark & \XSolidBrush & \XSolidBrush & \XSolidBrush
& 0.2553 & 0.7779
& 0.1392 & 0.7094
& 0.1153 & 0.6538
& 0.1074 & 0.6726
& 0.0676 & 0.6946 \\
\cline{5-14}

\XSolidBrush & \Checkmark & \Checkmark & \Checkmark
& 0.2762 & 0.8335
& 0.1218 & 0.7142
& 0.1491 & 0.7050
& 0.0683 & 0.7048
& 0.0661 & 0.6938 \\
\cline{5-14}

\Checkmark & \XSolidBrush & \Checkmark & \Checkmark
& 0.3126 & 0.8711
& 0.2196 & 0.7688
& 0.1473 & 0.6788
& 0.1080 & 0.7074
& 0.0864 & 0.7906 \\
\cline{5-14}

\Checkmark & \Checkmark & \XSolidBrush & \Checkmark
& 0.3359 & 0.8528
& 0.2102 & 0.7672
& 0.1607 & 0.6988
& 0.1107 & 0.7090
& 0.1191 & 0.8602 \\
\cline{5-14}

\Checkmark & \Checkmark & \Checkmark & \XSolidBrush
& 0.3450 & 0.8785
& 0.3245 & 0.7799
& 0.2021 & 0.7155
& 0.1746 & 0.7130
& 0.0693 & 0.7120\\
\cline{5-14}

\Checkmark & \XSolidBrush  & \Checkmark & \XSolidBrush
& 0.3418 & 0.8604
& 0.2404 & 0.7186
& 0.2200 & 0.7224
& 0.1961 & 0.7180
& 0.0730 & 0.7203 \\
\cline{5-14}

\Checkmark & \Checkmark & \Checkmark & \Checkmark
& \textbf{0.3731} & \textbf{0.8889}
& \textbf{0.3356} & \textbf{0.7814}
& \textbf{0.3136} & \textbf{0.7938}
& \textbf{0.2021} & \textbf{0.7367}
& \textbf{0.1646} & \textbf{0.9070} \\

\bottomrule
\end{tabular}
}
\caption{Ablation Study of SAFE Components. The best results are highlighted in \textbf{bold}.}
\label{tab:fullaba}
\end{table*}

\subsection{Plug-and-play Backbones}

To examine plug-and-play generality, we insert SAFE into six representative  reconstruction-style backbones: OmniAnomaly \citep{su2019omnianomaly}, AnomalyTransformer \citep{xu2022anomaly}, Donut \citep{xu2018donut}, TimesNet \citep{wu2023timesnet}, FITS \citep{xu2024fits}, and TimeMixer \citep{wang2024timemixer}. These models cover stochastic reconstruction, association-discrepancy modeling, variational reconstruction, temporal 2D modeling, frequency-domain modeling, and multiscale temporal mixing.

\subsection{Compared Baselines}
We compare SAFE with statistical and machine learning methods, linear forecasting models, neural detectors, Transformers, and time series foundation models. The neural baselines include OmniAnomaly \citep{su2019omnianomaly}, TimesNet \citep{wu2023timesnet}, FITS \citep{xu2024fits}, and AnomalyTransformer \citep{xu2022anomaly}. The remaining baselines include KMeansAD, PCA, DLinear/NLinear \citep{zeng2023transformers}, DADA \citep{shentu2024dada}, DCdetector \citep{yang2023dcdetector}, Lag-Llama \citep{rasul2024lagllama}, OFA \citep{zhou2023ofa}, PatchTST \citep{nie2023patchtst}, iTransformer \citep{liu2024itransformer}, TimesFM \citep{das2024timesfm}, and CATCH \citep{wu2025catch}.

\subsection{Plug-and-play Results}

Tables~\ref{tab:main} and~\ref{tab:main_univariate} show that SAFE consistently improves all six plugged-in backbones on both TSB-AD-M and TSB-AD-U. On TSB-AD-M, the average VUS-PR increases from 0.3138 to 0.4998, with notable gains on SWaT, SMD, and Exathlon, where VUS-PR improves from 0.2002 to 0.4979, 0.1725 to 0.3607, and 0.5748 to 0.9750, respectively. On TSB-AD-U, the average VUS-PR increases from 0.2110 to 0.3910, with strong improvements on OPPORTUNITY and CATSv2, from 0.1766 to 0.6450 and 0.1303 to 0.3083.

\subsection{Overall Comparison with State-of-the-art Methods}
Tables~\ref{tab:main} and~\ref{tab:main_univariate} report dataset-level results on seven datasets from each benchmark. For the overall comparison, we use the full evaluation splits of TSB-AD-U and TSB-AD-M. On TSB-AD-U, SAFE+AnomalyTransformer achieves the best results across all five metrics, with scores of 0.37, 0.82, 0.32, 0.72, and 0.35 for VUS-PR, VUS-ROC, AUC-PR, AUC-ROC, and Point-F1, respectively. SAFE+Donut ranks second in VUS-PR (0.34) and VUS-ROC (0.80). For comparison, iTransformer achieves a VUS-PR of 0.32. On TSB-AD-M, SAFE+Donut achieves the best VUS-PR (0.40), VUS-ROC (0.80), and AUC-ROC (0.75). SAFE+AnomalyTransformer ranks second in VUS-PR (0.39). For comparison, PCA, OmniAnomaly, and DADA each obtain a VUS-PR of 0.31. SAFE+AnomalyTransformer achieves the best Point-F1 (0.39) and ties SAFE+Donut for the best AUC-PR (0.34). Notably, even with a simple MLP backbone, SAFE reaches 0.30 VUS-PR on TSB-AD-U and 0.36 on TSB-AD-M. This suggests that the improvement does not mainly come from a complex backbone or larger model capacity, but from SAFE's dual-branch information processing design.

\subsection{Ablation Study}
To evaluate the contribution of each component, we plug SAFE into AnomalyTransformer and conduct ablation studies on SMD, MSL, SVDB, SMAP, and GECCO. As shown in Table~\ref{tab:fullaba}, the full model achieves the best results across all datasets and metrics, confirming the effectiveness of the complete design. For example, removing Mask reduces VUS-PR from 0.3136 to 0.2021 on SVDB and from 0.1646 to 0.0693 on GECCO. The FFT-only variant already improves the vanilla backbone, suggesting that introducing the spectral-anchor view is an effective way to reorganize time-series information for anomaly detection. Removing FFT, Cond, Freq, or Mask generally degrades performance, showing that spectral anchors, anchor-conditioned generation, frequency-enhanced representation, and PSFM-guided masked imputation all play important roles. Overall, these results suggest that SAFE’s gains come from the joint design of spectral anchoring and spectral-dynamics modeling.

\begin{figure*}[!t]
\centering
\includegraphics[width=\linewidth]{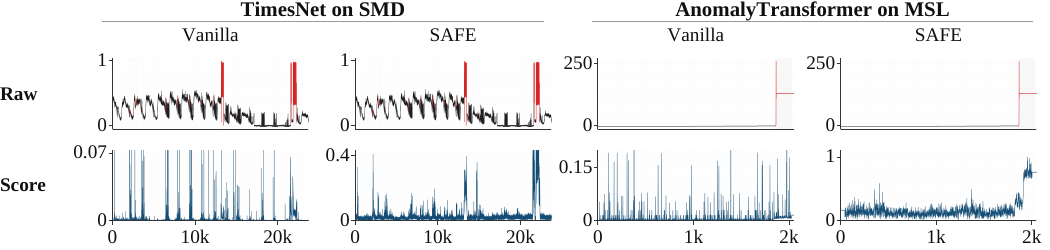}
\caption{Plug-and-play visualization of comparison between vanilla backbones and  SAFE-enhanced versions on representative SMD and MSL datasets.}
\label{fig:plugin_visualization}
\end{figure*}

\begin{figure*}[!t]
\centering
\includegraphics[width=\linewidth]{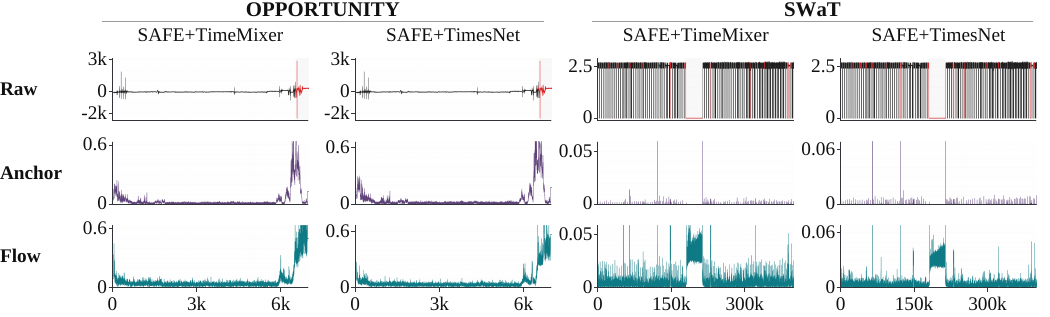}
\caption{Visualization of spectral-anchor reconstruction branch anomaly scores and spectral-dynamics generation branch anomaly scores of SAFE on representative OPPORTUNITY and SWaT subsets.}
\label{fig:score_visualization}
\end{figure*}

\subsection{Visualization Analysis}

Fig.~\ref{fig:plugin_visualization} compares vanilla
and SAFE-enhanced TimesNet \citep{wu2023timesnet}
on SMD and AnomalyTransformer on MSL.
SAFE yields sharper anomaly responses and more
stable scores in normal intervals, illustrating
its plug-and-play enhancement across different
backbones.

Fig.~\ref{fig:score_visualization} further visualizes the two scores in SAFE on representative OPPORTUNITY and SWaT subsets with TimeMixer \citep{wang2024timemixer} and TimesNet. The spectral-anchor reconstruction score mainly captures deviations from  spectral anchor regularities, while the spectral-dynamics generation score responds to regions with more complex local dynamics. Their different response patterns qualitatively indicate that SAFE processes anomaly-related information from two distinct views, yielding clearer and more complete detection.

\begin{figure}[!t]
\centering
\includegraphics[width=0.86\linewidth]{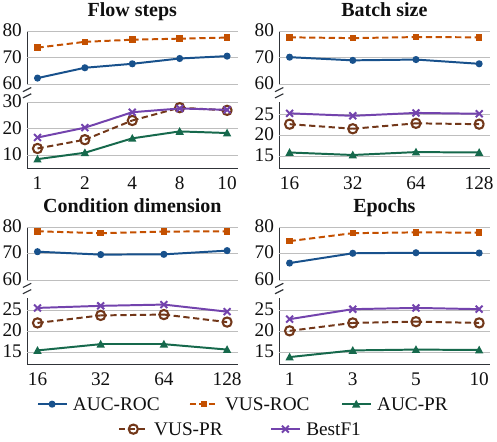}
\caption{Parameter sensitivity on MSL (scores in percent).}
\label{Framework_occ2}
\end{figure}

\subsection{Parameter Sensitivity Analysis}
We analyze SAFE's sensitivity on all MSL subsets with the MLP generative backbone, including flow steps, condition embedding dimension, batch size, and training epochs. As shown in Figure~\ref{Framework_occ2}, SAFE remains stable across different settings, suggesting that its performance does not rely on careful hyperparameter tuning. Increasing flow steps from 1 to 4 improves performance, with limited gains thereafter, indicating that a short generative process is sufficient. The condition embedding dimension and batch size have minor effects, and the model nearly converges within 3 epochs. These results support the robustness of SAFE.

\section{Conclusion}
In this paper, we propose SAFE, a lightweight plug-and-play framework for time series anomaly detection. SAFE alleviates the limitation of reconstruction-based detectors that encode spectral-anchor regularities and spectral dynamics within a single deterministic model. SAFE builds two coordinated branches: spectral-anchor reconstruction reuses the original detector to capture spectral-anchor regularities, while spectral-anchor-guided flow matching models spectral dynamics from patch-wise frequency-enhanced representations. During inference, MI-CFM performs masked conditional generation under spectral anchor condition. Experiments on TSB-AD univariate and multivariate benchmarks show that SAFE consistently improves diverse backbones and achieves competitive performance. Future work will explore adaptive spectral-anchor guidance and efficient online extensions.

\section*{Acknowledgments}
This work was supported by NSFC under grant No.U23A20326.

\bibliography{aaai2027}

\end{document}